\documentclass{article}
\usepackage[T1]{fontenc}
\usepackage[scale=0.92]{inter}
\usepackage[preprint]{colm2026_conference}

\usepackage{microtype}
\usepackage{amsmath,amssymb}
\usepackage{booktabs}
\usepackage{array}
\usepackage{colortbl}
\usepackage{tabularx}
\usepackage{placeins}
\usepackage{enumitem}
\usepackage{multirow}
\usepackage{subcaption}
\usepackage{xcolor}
\usepackage{tikz}
\usetikzlibrary{positioning,arrows.meta}
\usepackage{hyperref}
\usepackage{url}

\definecolor{darkblue}{rgb}{0, 0, 0.5}
\definecolor{msaccent}{HTML}{2563EB}
\definecolor{msfg}{HTML}{1C2B33}
\definecolor{msbg}{HTML}{F1F4F7}
\hypersetup{colorlinks=true, citecolor=darkblue, linkcolor=darkblue, urlcolor=darkblue,
  pdftitle={PaperGlass: Separating Adjudication from Serialization in Agentic Scientific Document Reconstruction},
  pdfauthor={Tangtangfang Fang}}

\setlist[itemize]{nosep, leftmargin=1.25em, topsep=1pt}
\newcommand{\PaperGlassName}{PaperGlass}

\newcommand{\StudyInputs}{12}
\newcommand{\StudyPages}{62}

\newcommand{\StudyQuestions}{16}

\title{PaperGlass: Separating Adjudication from Serialization in Agentic Scientific Document Reconstruction}

\author{Tangtangfang Fang \\
School of Engineering, Brown University \\
Providence, RI, USA \\
\texttt{tangtangfang\_fang@brown.edu}
}

\begin{document}

\maketitle
\lhead{Preprint.}

\begin{abstract}
Structured reconstruction of born-digital scientific documents requires semantic judgment over reading order, tables, equations, and citations, even though most target content already resides in the source. Asking multimodal language models to jointly perform \emph{adjudication} and verbatim \emph{serialization} couples distinct failure modes, causing omissions, numeric drift, and malformed markup. We study a model-agnostic output interface that separates these responsibilities: the model expresses decisions over provenance-scoped handles (referencing source lines, inspected table grids, host-compiled expressions, and revision-bound citation candidates), while a deterministic host runtime materializes and verifies the document. We instantiate this interface in \PaperGlassName{} on scientific PDFs targeting self-contained, reflowable HTML, where real-browser inspection directly verifies rendered mathematics, link navigation, and narrow-viewport layout. With the same interface, locally deployed Qwen4-35B-A3B and Qwen3.8 Flash Next both achieve 100\% full-article delivery, up from 0\% under single-pass conversion. Both backends reach zero-false-positive citation F1 (98.2\% and 97.9\%), 100\% cross-page join F1, table TEDS above 96\%, and zero page-level horizontal overflow across all tested viewports. In a controlled formula serialization study, switching from direct MathML to host-compiled \LaTeX{} cuts mean output tokens per session by 61.4\% on Qwen4-35B-A3B and 66.1\% on Qwen3.8 Flash Next. Code and evaluation artifacts are available at \url{https://github.com/xiaoran007/PaperGlass}.

\end{abstract}

\section{Introduction}
\label{sec:intro}

Structured reconstruction of born-digital scientific documents (recovering reading order, section hierarchy, tables, equations, figures, and bibliographic links from fixed-layout PDFs) supports accessible reading, archival preservation, and downstream retrieval or agentic reasoning. Specialist pipelines combine layout detection, OCR, table structure models, and formula extractors, or train end-to-end vision--language linearizers \citep{blecher2023nougat,wang2024mineru,livathinos2025docling,poznanski2025olmocr}. They achieve high throughput but frequently split paragraphs across pages, omit navigable citations, drop table captions, or emit HTML that overflows narrow viewports. General multimodal language models reason flexibly across layouts, yet prompting them to transcribe entire documents directly induces silent omissions, numeric drift, and markup syntax errors, especially in small-to-medium locally deployed models.

The bottleneck lies in the output interface: \emph{what should a model generate when most target content already exists in the input PDF?} Standard generative pipelines force one token stream to solve both \emph{adjudication} (choosing a structural reading supported by visual and geometric evidence) and \emph{serialization} (emitting exact prose, numeric table cells, well-formed MathML, and hyperlinked markup). Coupling both tasks mixes unrelated failure modes: a model can identify a table header yet transpose digits while copying cells, parse a fraction yet emit invalid MathML, or copy a compressed citation \mbox{[4]--[6]} without linking entry~5 (while expanding it alters the printed text).

We advocate separating these responsibilities: the model expresses semantic decisions at the adjudication level, while a deterministic host runtime materializes their consequences from verified source evidence. We instantiate this principle in \PaperGlassName{}, a model-agnostic harness that builds a format-neutral semantic document $D=(T,B,I)$ via typed, provenance-scoped handles. Rather than rewriting markup, the model selects source line spans, binds inspected table grids with explicit patches, adopts host-compiled expressions, and confirms revision-bound citation candidates (including atomic ranges such as \mbox{[4]--[6]}). Although $D$ can target Markdown, JATS XML, or \LaTeX{}, we render self-contained HTML so real-browser checks verify equations, link navigation, and narrow-viewport layout directly.

Our contributions are: (1) formalizing provenance-scoped handles, atomic revision transitions, and revision-fresh validation for mutable document edits; (2) implementing \PaperGlassName{} to decouple deterministic verification from an injected multimodal backend; and (3) evaluating isolated serialization controls and full-document reconstruction across two small-to-medium backends and specialist baselines, analyzing fidelity, inspection behavior, and total interaction cost.

\section{Related Work}
\label{sec:related}

\paragraph{Document parsing and structured reconstruction.}
Most PDF converters perform single-pass linearization: end-to-end VLMs such as Nougat \citep{blecher2023nougat} and olmOCR \citep{poznanski2025olmocr} transcribe page images to Markdown, whereas modular pipelines such as MinerU \citep{wang2024mineru} and Docling \citep{livathinos2025docling} chain specialized layout, table, and formula extractors. Recent agentic systems iterate over drafts: ParseFixer repairs parser Markdown via selective multimodal checks \citep{yu2026parsefixer}, and CADP reconstructs pages through compilable \LaTeX{} and code \citep{jin2026cadp}. \PaperGlassName{} instead edits a format-neutral semantic state through typed handles backed by runtime provenance and scope checks.

\paragraph{Scholarly reading interfaces and bibliographic parsing.}
SciA11y converts scientific PDFs into navigable HTML with linked references for screen-reader and low-vision access \citep{wang2021scia11y}, motivating our browser checks on link activation and narrow-viewport reflow. GROBID parses bibliographic metadata into structured TEI XML \citep{lopez2009grobid}, providing a citation-relation baseline distinct from executable browser links.

\paragraph{Copying, delegation, and agent interfaces.}
Pointer-generator networks copy source tokens \citep{see2017pointer}, PAL delegates symbolic execution to an interpreter \citep{gao2023pal}, PICARD constrains autoregressive decoding to valid syntax \citep{scholak2021picard}, and SWE-agent shows that agent--computer interface design governs reliability \citep{yang2024sweagent}. \PaperGlassName{} applies these ideas to stateful document reconstruction, enforcing provenance- and revision-scoped invariants that syntax-only constraints cannot check (Section~\ref{sec:method}).

\section{Method}
\label{sec:method}
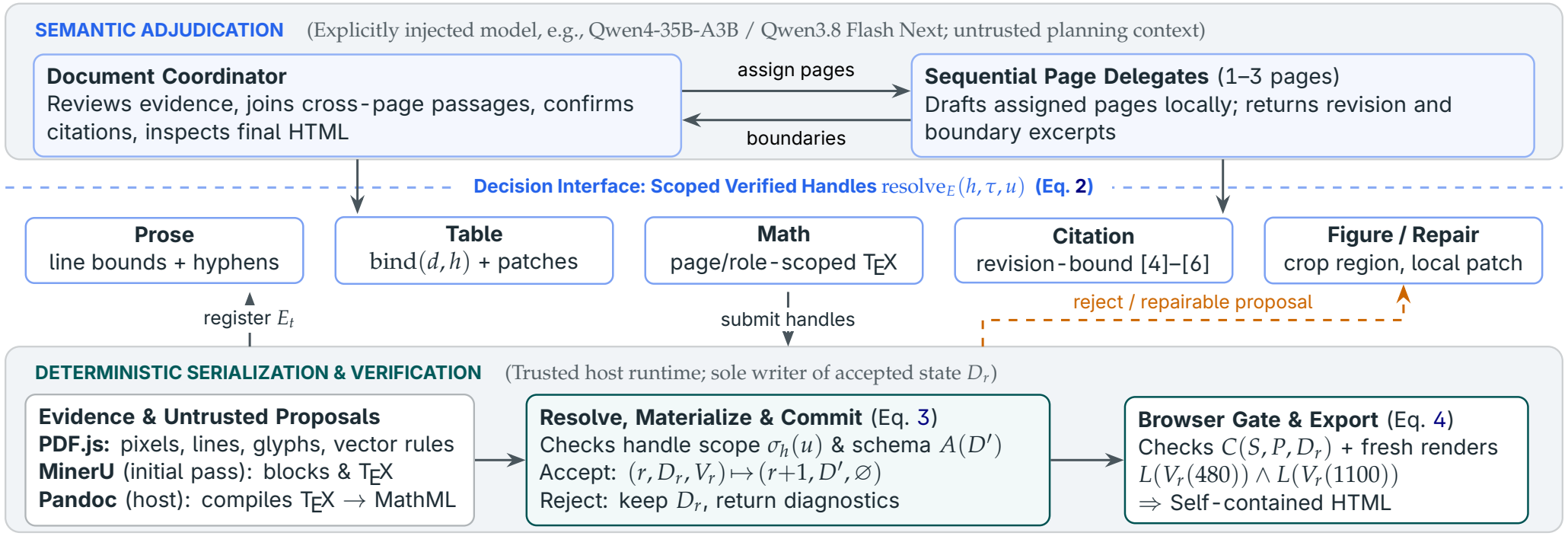
\begin{figure}[t]
  \centering
  \resizebox{0.97\textwidth}{!}{%
  \begin{tikzpicture}[
    font=\sffamily\fontsize{8}{9.5}\selectfont,
    >=Stealth,
    band/.style={draw=msfg!22, rounded corners=5pt, fill=msbg, line width=0.6pt},
    card/.style={draw=msfg!35, rounded corners=3.5pt, fill=white, align=left, inner sep=5.5pt, line width=0.6pt, text=msfg},
    modelcard/.style={draw=msaccent!50, rounded corners=3.5pt, fill=msaccent!5, align=left, inner sep=5.5pt, line width=0.65pt, text=msfg},
    gatecard/.style={draw=teal!65!black, rounded corners=3.5pt, fill=teal!5, align=left, inner sep=5.5pt, line width=0.65pt, text=msfg},
    pill/.style={draw=msaccent!60, rounded corners=3pt, fill=white, align=center, inner xsep=4pt, inner ysep=3.5pt, line width=0.65pt, text=msfg},
    arr/.style={->, line width=0.78pt, draw=msfg!80},
    revarr/.style={->, dashed, line width=0.78pt, draw=orange!80!black},
    lbl/.style={font=\sffamily\fontsize{7}{8.5}\selectfont, text=msfg, fill=white, inner sep=1.5pt}
  ]
    \node[band, minimum width=18.8cm, minimum height=1.88cm] (topband) at (0, 2.52) {};
    \node[anchor=north west, font=\sffamily\fontsize{7}{8.5}\selectfont\bfseries, text=msaccent] at ([xshift=7pt,yshift=-3pt]topband.north west)
      {SEMANTIC ADJUDICATION \quad\textnormal{\textcolor{msfg!75}{(Explicitly injected model, e.g., Qwen4-35B-A3B / Qwen3.8 Flash Next; untrusted planning context)}}};

    \node[modelcard, text width=7.5cm, inner sep=4.5pt] (coord) at (-5.15, 2.23)
      {\textbf{Document Coordinator}\\
       Reviews evidence, joins cross-page passages, confirms citations, inspects final HTML};
    \node[modelcard, text width=7.2cm, inner sep=4.5pt] (deleg) at (5.30, 2.23)
      {\textbf{Sequential Page Delegates} (1--3 pages)\\
       Drafts assigned pages locally; returns revision and boundary excerpts};
    \draw[arr] ([yshift=5pt]coord.east) -- node[above, font=\sffamily\fontsize{7}{8.5}\selectfont] {assign pages} ([yshift=5pt]deleg.west);
    \draw[arr] ([yshift=-5pt]deleg.west) -- node[below, font=\sffamily\fontsize{7}{8.5}\selectfont] {boundaries} ([yshift=-5pt]coord.east);

    \draw[dashed, msaccent!55, line width=0.8pt] (-9.4, 1.24) -- (9.4, 1.24);
    \node[font=\sffamily\fontsize{7}{8.5}\selectfont\bfseries, text=msaccent, fill=white, inner xsep=6pt] at (0, 1.24)
      {Decision Interface: Scoped Verified Handles $\operatorname{resolve}_E(h,\tau,u)$ \ (Eq.~\ref{eq:resolve})};

    \node[pill, minimum width=3.35cm, inner ysep=3pt] (h1) at (-7.48, 0.48) {\textbf{Prose}\\line bounds + hyphens};
    \node[pill, minimum width=3.35cm, inner ysep=3pt] (h2) at (-3.74, 0.48) {\textbf{Table}\\$\mathrm{bind}(d,h)$ + patches};
    \node[pill, minimum width=3.35cm, inner ysep=3pt] (h3) at ( 0.00, 0.48) {\textbf{Math}\\page/role-scoped \TeX{}};
    \node[pill, minimum width=3.35cm, inner ysep=3pt] (h4) at ( 3.74, 0.48) {\textbf{Citation}\\revision-bound \mbox{[4]--[6]}};
    \node[pill, minimum width=3.35cm, inner ysep=3pt] (h5) at ( 7.48, 0.48) {\textbf{Figure / Repair}\\crop region, local patch};

    \node[band, minimum width=18.8cm, minimum height=2.24cm] (botband) at (0, -1.80) {};
    \node[anchor=north west, font=\sffamily\fontsize{7}{8.5}\selectfont\bfseries, text=teal!70!black] at ([xshift=7pt,yshift=-3pt]botband.north west)
      {DETERMINISTIC SERIALIZATION \& VERIFICATION \quad\textnormal{\textcolor{msfg!75}{(Trusted host runtime; sole writer of accepted state $D_r$)}}};

    \node[card, text width=5.10cm, inner sep=4.5pt] (ev) at (-6.45, -2.05)
      {\textbf{Evidence \& Untrusted Proposals}\\
       \textbf{PDF.js:} pixels, lines, glyphs, vector rules\\
       \textbf{MinerU} (initial pass): blocks \& \TeX{}\\
       \textbf{Pandoc} (host): compiles \TeX{} $\to$ MathML};
    \node[gatecard, text width=6.00cm, inner sep=4.5pt] (commit) at (0.05, -2.05)
      {\textbf{Resolve, Materialize \& Commit} (Eq.~\ref{eq:transition})\\
       Checks handle scope $\sigma_h(u)$ \& schema $A(D')$\\
       Accept: $(r,D_r,V_r)\!\mapsto\!(r{+}1,D',\varnothing)$\\
       Reject: keep $D_r$, return diagnostics};
    \node[gatecard, text width=4.55cm, fill=white, inner sep=4.5pt] (exp) at (6.55, -2.05)
      {\textbf{Browser Gate \& Export} (Eq.~\ref{eq:export})\\
       Checks $C(S,P,D_r)$ + fresh renders\\
       $L(V_r(480)) \land L(V_r(1100))$\\
       $\Rightarrow$ Self-contained HTML};

    \draw[arr] (ev.east) -- (commit.west);
    \draw[arr] (commit.east) -- (exp.west);

    \draw[arr] (-5.15, 1.58) -- (-5.15, 0.92);
    \draw[arr] ( 5.30, 1.58) -- ( 5.30, 0.92);
    \draw[arr] (-6.45, -0.68) -- node[lbl, pos=0.5] {register $E_t$} (-6.45, -0.02);
    \draw[arr] ( 0.05, -0.02) -- node[lbl, pos=0.5] {submit handles} ( 0.05, -0.68);
    \draw[revarr] (2.40, -0.68) -- (2.40, -0.36) -- node[above, font=\sffamily\fontsize{7}{8.5}\selectfont, text=orange!80!black, yshift=-1pt] {reject / repairable proposal} (7.48, -0.36) -- (h5.south);
  \end{tikzpicture}%
  }
  \caption{Architecture of \PaperGlassName{}. An explicitly injected model adjudicates (top) over provenance-scoped handles (middle), while the trusted host manages evidence, \TeX{} compilation, atomic transitions, and browser checks (bottom). Only the host advances $D_r$; rejected edits return diagnostics and optional repairs.}
  \label{fig:architecture}
\end{figure}

\subsection{Decision Interface and Provenance-Scoped Handles}
\label{sec:interface}

Given a born-digital PDF $S$ and an ordered page selection $P$, the agent constructs a format-neutral document $D=(T,B,I)$ with title $T$, ordered source-grounded blocks $B$, and localized uncertainties $I$. The agent sees PDF-derived evidence and parser proposals. Authoring files and reference editions are withheld. A deterministic renderer $R$ produces self-contained HTML from $D$ and its assets (Figure~\ref{fig:architecture}).

Consider a single-page table with layout and headers $d$. The model can transcribe the body as $\widehat X$ or request rows from a grid identified by a valid handle $h$. The host materializes either action in environment $E$ before applying any cell patches.
\begin{equation}
 M_E(\mathrm{literal},d,\widehat X)=\mathrm{table}(d,\widehat X),
 \qquad
 M_E(\mathrm{bind},d,h)=\mathrm{table}(d,X_E(h)).
 \label{eq:table}
\end{equation}
Here $X_E(h)$ contains the rows extracted from the grid resolved by Eq.~\ref{eq:resolve}. Reusing rows avoids copying errors but can propagate extraction errors.

\paragraph{Scoped handle resolution.}
The host environment $E$ provides a partial map $E(h)=(\tau_h,v_h,\sigma_h)$. The host retrieves $v_h$ by ID or derives it from source evidence and the current draft. The predicate $\sigma_h$ checks the usage context $u$, such as assigned pages, layout role, or revision. For requested type $\tau$,
\begin{equation}
 \operatorname{resolve}_{E}(h,\tau,u)=
 \begin{cases}
 v_h & \text{if }h\in\operatorname{dom}(E),\ \tau_h=\tau,\ \sigma_h(u)=1,\\
 \bot & \text{otherwise}.
 \end{cases}
 \label{eq:resolve}
\end{equation}
The same lookup covers prose selectors, inspected grids, compiled equations, citation candidates, and figure crops. Scope checks vary by type. For instance, compiled equations must match a source page and the requested inline or display role. The model judges semantic suitability.

\paragraph{Evidence and payload trade-offs.}
PDF.js supplies renders, lines, glyphs, and vector rules. MinerU parses selected pages once upfront. During page inspection, Pandoc compiles a bounded subset of proposed \TeX{} expressions into candidate MathML. All proposals remain untrusted. For fixed headers and layout, a literal body with $n$ escaped strings of byte lengths $b_i$ transmits at least $\sum_i b_i$ bytes. Reusing rows from $k$ inspected grids takes $k$ IDs plus patch positions and values. Session costs include inspection and repair.

\subsection{State Transitions, Citation Binding, and Export Verification}
\label{sec:revision}

The host executes model actions sequentially. At step $t$, it maintains $E_t$, the accepted document $D_r$ at revision $r$, and a mutable map $V_r$ from viewport widths to browser diagnostics. Initially $(r,D_r,V_r)=(0,\bot,\varnothing)$. Materializing an edit yields a candidate $D'$ or $\bot$ on failure. Set $A(\bot)=0$. For a candidate, $A(D')$ holds exactly when structural validation, math normalization, and rendering succeed under $E_t$. The accepted state updates atomically as
\begin{equation}
 (r,D_r,V_r)\longmapsto
 \begin{cases}
 (r+1,D',\varnothing) & \text{if } A(D'),\\
 (r,D_r,V_r) & \text{otherwise}.
 \end{cases}
 \label{eq:transition}
\end{equation}
Rejections return diagnostics and may retain a proposal with stable block IDs for repair against revision $r$.

\paragraph{Revision-bound citation adjudication.}
The audit offers a single handle for \mbox{[4]--[6]} only if all three entries resolve uniquely. Upon confirmation, the host links all three, preserving the printed range and binding the dash to \emph{Reference [5]}. Author--year mentions resolve independently. With unique entries for both suffixes, \emph{Lee (2022a, 2022b)} yields two candidates, while ambiguous \emph{Lee (2022)} yields none. Any accepted edit invalidates all candidate IDs from the preceding revision.

\paragraph{Export gate, freshness, and delegation.}
The content check $C$ requires a draft with evidence and content for each selected page, valid grid bindings where supplied, resolved explicit links, and correction or localized acknowledgment of flagged omissions and numeric changes. The layout check $L$ requires no detected root overflow (1\,CSS pixel tolerance), broken images, or external assets, and matching rendered and semantic table counts. Writing out the context omitted in Figure~\ref{fig:architecture}, we require
\begin{equation}
 C_{E_t}(S,P,D_r)\ \land\quad
 \bigwedge_{w\in\{480,1100\}} L_{D_r}(V_r(w)),
 \label{eq:export}
\end{equation}
where missing checks yield $\bot$ and $L_D(\bot)=0$. Only inspections of the current accepted HTML populate $V_r$. Each commit clears $V_r$, and rejected edits preserve it (Eq.~\ref{eq:transition}). Thus both required checks at export follow the last commit. A coordinator may delegate 1--3 consecutive undrafted pages at a time under the shared model and budget, then review page boundaries. Changing the model leaves the host checks fixed.

\section{Experimental Setup}
\label{sec:evaluation}

We evaluate our output interface on two locally deployed, quantized (\texttt{GSQ-RCO-IQ3\_S}) small-to-medium backends, \texttt{Qwen4-35B-A3B} and \texttt{Qwen3.8 Flash Next}, under identical prompt, tool, and runtime interfaces with single-request concurrency (concurrency~1). Full input manifests, page-scaled budgets, and scoring scripts are released in the repository.

\subsection{Controlled Formula Serialization}
\label{sec:paired}

To isolate output serialization under fixed evidence, we run a paired comparison over 34 formula renderings across five typefaces (10 base, 12 layout/font variants, and 12 transfer expressions). Each rendering runs two sessions with identical cropped images, inline/display roles, and access to the PDF formula inspection tool, differing only in submission format: direct MathML ($\mathrm{ML}$) versus bare \LaTeX{} ($\mathrm{TeX}$) compiled by Pandoc. Alternating format order across both backends yields 136 sessions scored in the same browser. Letting $O_{mi}^{f}$ denote total session output tokens (including reasoning and retries) and $N_{mi}^{f}\in\{0,1\}$ denote normalized notation agreement for model $m$ and item $i$, we jointly estimate paired output and fidelity effects as $\Delta_O(m)=\frac{1}{34}\sum_i(O_{mi}^{\mathrm{TeX}}-O_{mi}^{\mathrm{ML}})$ and $\Delta_N(m)=\frac{1}{34}\sum_i(N_{mi}^{\mathrm{TeX}}-N_{mi}^{\mathrm{ML}})$, clustering repeated formula bodies in bootstrap intervals.

\subsection{End-to-End Document Benchmark and Metrics}
\label{sec:documents}

We evaluate full-document reconstruction on a frozen panel of \StudyInputs{} born-digital PDFs (\StudyPages{} pages): eight complete articles (four arXiv CS, two eLife, two READoc), two controlled table test pages, and two olmOCR-Bench math pages, evenly split into six development and six held-out inputs. Under matched page-scaled token, call, and time budgets using the same fixed harness version, each model executes a \textbf{Fixed} single-pass baseline (one submission per page from pixels and native lines, no interactive repair or cross-page review) and the \textbf{\PaperGlassName{}} workflow, with execution order balanced across both splits and reversed across models. External baselines comprise native outputs from MinerU Standard (Markdown), formula-enabled Docling (HTML), and GROBID TEI citation relations on the six reference-bearing articles.

We report one final run per input, backend, and workflow. Failed deliveries receive zero recovery credit and count toward the reported cost. We score: (1) delivery across all \StudyInputs{} inputs and eight full articles; (2) occurrence-level citation F1 over 196 edges (144 CS author--year, 13 CS numeric, 39 eLife) plus offline Chromium click navigation at 320, 480, and 1100\,px; (3) cross-page paragraph join F1 over five-word anchors; (4) document-level CS table TEDS \citep{zhong2020pubtabnet} and exact cells and headers on controlled table pages; (5) READoc heading TEDS and paragraph order distance \citep{li2025readoc}; (6) editable expression accuracy on \StudyQuestions{} olmOCR-Bench math items \citep{poznanski2025olmocr2}; and (7) offline browser root overflow at 320, 480, and 1100\,px (with 320\,px strictly held out).

\section{Results}
\label{sec:results}

\subsection{Formula Serialization and Inspection Calibration}
\label{sec:res-format}

\begin{figure}[!ht]
  \centering
  \resizebox{\linewidth}{!}{%
  \begin{tikzpicture}[
    font=\sffamily\fontsize{8}{9.5}\selectfont,
    >=Stealth,
    mlbar/.style={fill=msfg!22, draw=msfg!55, line width=0.55pt},
    texbar/.style={fill=msaccent!82, draw=msaccent, line width=0.55pt},
    grid/.style={draw=msfg!12, line width=0.45pt},
    axis/.style={draw=msfg!55, line width=0.65pt},
    val/.style={font=\sffamily\fontsize{7}{8}\selectfont, text=msfg},
    bval/.style={font=\sffamily\fontsize{7}{8}\selectfont\bfseries, text=msaccent!90!black}
  ]
    \node[mlbar, minimum width=0.34cm, minimum height=0.20cm, inner sep=0pt] (leg1) at (5.6, 4.55) {};
    \node[anchor=west, font=\sffamily\fontsize{7.5}{9}\selectfont, text=msfg] at (5.82, 4.55) {Direct MathML};
    \node[texbar, minimum width=0.34cm, minimum height=0.20cm, inner sep=0pt] (leg2) at (8.5, 4.55) {};
    \node[anchor=west, font=\sffamily\fontsize{7.5}{9}\selectfont, text=msfg] at (8.72, 4.55) {Host-compiled \LaTeX{} (Pandoc)};

    \node[anchor=west, font=\sffamily\fontsize{8.2}{9.5}\selectfont\bfseries, text=msfg] at (-0.15, 3.92)
      {(a) Generation Cost (Output Tokens $\downarrow$)};

    \foreach \yval/\ylab in {0/0, 300/300, 600/600, 900/900} {
      \pgfmathsetmacro{\yy}{\yval*0.0032}
      \draw[grid] (0, \yy) -- (5.80, \yy);
      \node[anchor=east, font=\sffamily\fontsize{6.8}{8}\selectfont, text=msfg!70] at (-0.08, \yy) {\ylab};
    }
    \draw[axis] (0, 0) -- (5.80, 0);
    \draw[axis] (0, 0) -- (0, 3.15);

    \filldraw[mlbar]  (0.58, 0) rectangle (1.33, 2.879);
    \filldraw[texbar] (1.47, 0) rectangle (2.22, 1.112);
    \node[val, above=1pt]  at (0.955, 2.879) {899.7};
    \node[bval, above=1pt] at (1.845, 1.112) {347.6};
    \draw[->, msaccent, line width=0.75pt] (1.33, 2.55) -- (1.845, 2.55) -- (1.845, 1.56);
    \node[fill=msaccent!10, draw=msaccent!50, rounded corners=2pt, inner xsep=3pt, inner ysep=1.5pt,
          font=\sffamily\fontsize{7}{8}\selectfont\bfseries, text=msaccent] at (1.92, 2.15) {$-$61.4\%};
    \node[font=\sffamily\fontsize{7.5}{9}\selectfont\bfseries, text=msfg] at (1.40, -0.32) {Qwen4-35B-A3B};
    \node[font=\sffamily\fontsize{6.6}{8}\selectfont, text=msfg!70] at (1.40, -0.64) {5.53 $\to$ 2.72\,s ($-$50.8\%)};

    \filldraw[mlbar]  (3.53, 0) rectangle (4.28, 1.668);
    \filldraw[texbar] (4.42, 0) rectangle (5.17, 0.565);
    \node[val, above=1pt]  at (3.905, 1.668) {521.4};
    \node[bval, above=1pt] at (4.795, 0.565) {176.6};
    \draw[->, msaccent, line width=0.75pt] (4.28, 1.50) -- (4.795, 1.50) -- (4.795, 0.98);
    \node[fill=msaccent!10, draw=msaccent!50, rounded corners=2pt, inner xsep=3pt, inner ysep=1.5pt,
          font=\sffamily\fontsize{7}{8}\selectfont\bfseries, text=msaccent] at (4.84, 1.88) {$-$66.1\%};
    \node[font=\sffamily\fontsize{7.5}{9}\selectfont\bfseries, text=msfg] at (4.35, -0.32) {Qwen3.8 Flash Next};
    \node[font=\sffamily\fontsize{6.6}{8}\selectfont, text=msfg!70] at (4.35, -0.64) {7.16 $\to$ 2.93\,s ($-$59.1\%)};

    \begin{scope}[xshift=7.10cm]
      \node[anchor=west, font=\sffamily\fontsize{8.2}{9.5}\selectfont\bfseries, text=msfg] at (-0.15, 3.92)
        {(b) Inspection Propensity vs.\ Notation \& Ink Fidelity (out of 34)};

      \foreach \yval/\ylab in {0/0, 12/12, 24/24, 34/34} {
        \pgfmathsetmacro{\yy}{\yval*0.09}
        \draw[grid] (0, \yy) -- (8.85, \yy);
        \node[anchor=east, font=\sffamily\fontsize{6.8}{8}\selectfont, text=msfg!70] at (-0.08, \yy) {\ylab};
      }
      \draw[axis] (0, 0) -- (8.85, 0);
      \draw[axis] (0, 0) -- (0, 3.22);

      \draw[dashed, msfg!28, line width=0.6pt] (4.42, -0.72) -- (4.42, 3.55);
      \node[font=\sffamily\fontsize{7.5}{9}\selectfont\bfseries, text=msfg] at (2.20, 3.50) {Qwen4-35B-A3B};
      \node[font=\sffamily\fontsize{7.5}{9}\selectfont\bfseries, text=msfg] at (6.65, 3.50) {Qwen3.8 Flash Next};

      \filldraw[mlbar]  (0.32, 0) rectangle (0.82, 2.88);
      \filldraw[texbar] (0.88, 0) rectangle (1.38, 1.62);
      \node[val, above=1pt]  at (0.57, 2.88) {32};
      \node[bval, above=1pt] at (1.13, 1.62) {18};
      \node[font=\sffamily\fontsize{7.2}{8.5}\selectfont, text=msfg] at (0.85, -0.28) {Inspect};

      \filldraw[mlbar]  (1.70, 0) rectangle (2.20, 2.61);
      \filldraw[texbar] (2.26, 0) rectangle (2.76, 2.61);
      \node[val, above=1pt]  at (1.95, 2.61) {29};
      \node[bval, above=1pt] at (2.51, 2.61) {29};
      \node[font=\sffamily\fontsize{7.2}{8.5}\selectfont, text=msfg] at (2.23, -0.28) {Notation};

      \filldraw[mlbar]  (3.08, 0) rectangle (3.58, 1.53);
      \filldraw[texbar] (3.64, 0) rectangle (4.14, 2.16);
      \node[val, above=1pt]  at (3.33, 1.53) {17};
      \node[bval, above=1pt] at (3.89, 2.16) {24};
      \node[fill=teal!10, draw=teal!60!black, rounded corners=2pt, inner xsep=2.5pt, inner ysep=1pt,
            font=\sffamily\fontsize{6.6}{7.5}\selectfont\bfseries, text=teal!70!black] at (3.89, 2.72) {$+$7};
      \node[font=\sffamily\fontsize{7.2}{8.5}\selectfont, text=msfg] at (3.61, -0.28) {Ink};
      \node[font=\sffamily\fontsize{6.6}{8}\selectfont, text=teal!70!black] at (2.23, -0.64) {18 inspected, 29 notation matches};

      \filldraw[mlbar]  (4.75, 0) rectangle (5.25, 2.88);
      \filldraw[fill=orange!75, draw=orange!80!black, line width=0.55pt] (5.31, 0) rectangle (5.81, 0.27);
      \node[val, above=1pt] at (5.00, 2.88) {32};
      \node[font=\sffamily\fontsize{7}{8}\selectfont\bfseries, text=orange!80!black, above=1pt] at (5.56, 0.27) {3};
      \draw[->, orange!80!black, line width=0.8pt] (5.25, 2.60) -- (5.56, 2.60) -- (5.56, 0.72);
      \node[fill=orange!10, draw=orange!75!black, rounded corners=2pt, inner xsep=2.5pt, inner ysep=1pt,
            font=\sffamily\fontsize{6.6}{7.5}\selectfont\bfseries, text=orange!80!black] at (5.56, 1.72) {$-$29};
      \node[font=\sffamily\fontsize{7.2}{8.5}\selectfont, text=msfg] at (5.28, -0.28) {Inspect};

      \filldraw[mlbar]  (6.13, 0) rectangle (6.63, 2.88);
      \filldraw[texbar] (6.69, 0) rectangle (7.19, 2.16);
      \node[val, above=1pt]  at (6.38, 2.88) {32};
      \node[bval, above=1pt] at (6.94, 2.16) {24};
      \node[fill=orange!10, draw=orange!75!black, rounded corners=2pt, inner xsep=2.5pt, inner ysep=1pt,
            font=\sffamily\fontsize{6.6}{7.5}\selectfont\bfseries, text=orange!80!black] at (6.94, 2.72) {$-$8};
      \node[font=\sffamily\fontsize{7.2}{8.5}\selectfont, text=msfg] at (6.66, -0.28) {Notation};

      \filldraw[mlbar]  (7.51, 0) rectangle (8.01, 1.89);
      \filldraw[texbar] (8.07, 0) rectangle (8.57, 1.80);
      \node[val, above=1pt]  at (7.76, 1.89) {21};
      \node[bval, above=1pt] at (8.32, 1.80) {20};
      \node[font=\sffamily\fontsize{7.2}{8.5}\selectfont, text=msfg] at (8.04, -0.28) {Ink};
      \node[font=\sffamily\fontsize{6.6}{8}\selectfont, text=orange!80!black] at (6.66, -0.64) {3 inspected, 24 notation matches};
    \end{scope}
  \end{tikzpicture}%
  }
  \caption{Controlled formula serialization across 34 paired renderings per backend (136 sessions). \textbf{(a)} Delegating MathML compilation to Pandoc cuts mean output tokens (including reasoning and retries) by over 60\% and halves latency on both models. \textbf{(b)} Inspect counts sessions with at least one formula inspection call. Notation and Ink count renderings with matching normalized notation and pixel-identical ink, respectively.}
  \label{fig:formula}
\end{figure}
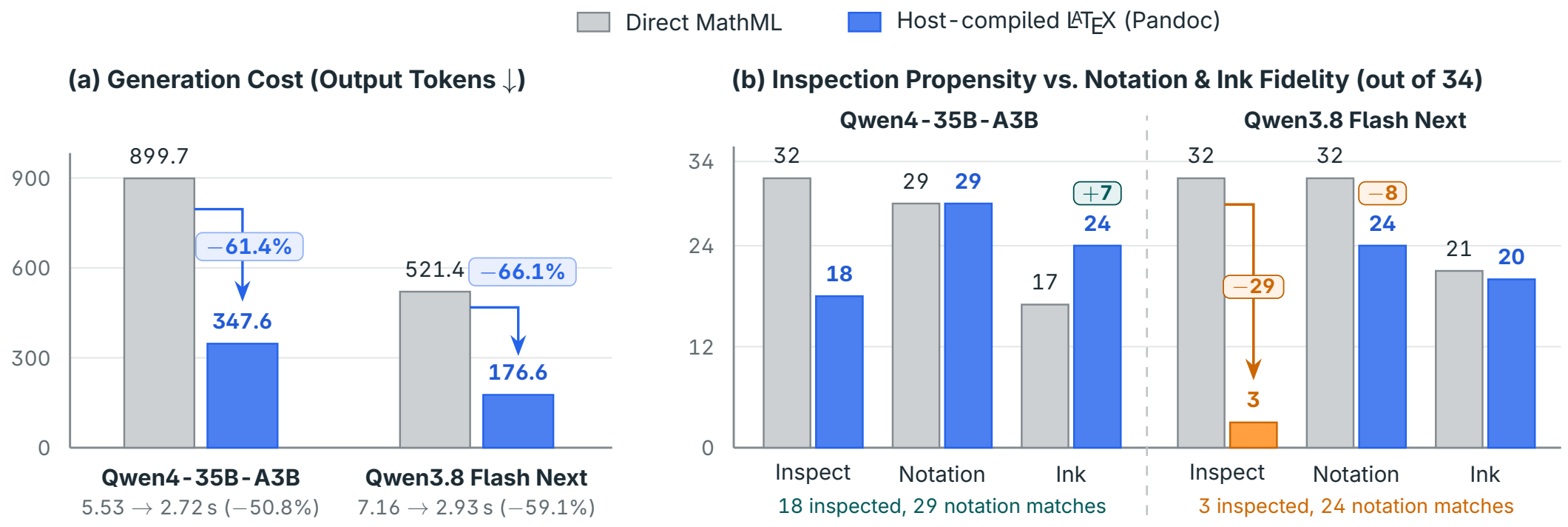

Delegating MathML compilation to Pandoc reduces output tokens on 33 of 34 paired renderings for both backends (Figure~\ref{fig:formula}a), cutting mean output by 61.4\% on Qwen4-35B-A3B ($\Delta_O=-552\ [-877,-182]$) and 66.1\% on Qwen3.8 Flash Next ($\Delta_O=-345\ [-466,-256]$) while halving latency (50.8\% and 59.1\% reductions).

With direct MathML, both backends invoked the formula inspection tool in 32 of 34 sessions. With \LaTeX{}, inspection fell to 18 sessions on Qwen4-35B-A3B and three on Qwen3.8 Flash Next (Figure~\ref{fig:formula}b). On Qwen4-35B-A3B, notation matches held at 29/34 ($\Delta_N=0.00$, three gains and three losses), while first-try acceptances rose from 24 to 33 and pixel-identical renderings from 17 to 24. On Qwen3.8 Flash Next, notation matches fell from 32 to 24 ($\Delta_N=-0.24\ [-0.38,-0.11]$), with six of the eight losses on transfer items. Less frequent inspection may have contributed to these losses, but the experiment did not vary inspection independently of submission format.

\begin{table}[!ht]
\centering\footnotesize
\caption{End-to-end document reconstruction and total wall-clock time on the paired 12-input panel (62 pages; GROBID covers the 6 citation-bearing articles). Delivery is the percentage of completed inputs (8/8 full articles for MinerU, Docling, and both PaperGlass runs; 0/8 for both Fixed runs). Citation F1 (196 edges; GROBID shows strict--identifier TEI range), Join F1, CS Table TEDS (3 papers), and READoc Heading TEDS are percentages. Math counts editable expressions out of 16; Overflow lists HTML files overflowing at 320/480/1100\,px; Time sums task duration in minutes excluding offline scoring. Dashes mark unemitted modalities.}
\label{tab:documents}
\begingroup
\fontsize{8}{9.8}\selectfont
\setlength{\tabcolsep}{2.2pt}
\setlength{\aboverulesep}{0pt}
\setlength{\belowrulesep}{0pt}
\renewcommand{\arraystretch}{1.18}
\begin{tabularx}{\linewidth}{@{}Xrrrrrrcr@{}}
\toprule
Method & Delivery $\uparrow$ & Citation $\uparrow$ & Join $\uparrow$ & Table $\uparrow$ & Heading $\uparrow$ & Math $\uparrow$ & Overflow $\downarrow$ & Time $\downarrow$ \\
\midrule
MinerU Standard & 100\% & --- & 97.3 & 86.0 & \textbf{100.0} & \textbf{15}/16 & --- & 4.4 \\
Docling (formulas) & 100\% & --- & 88.2 & 80.0 & 62.9 & 1/16 & 10/7/4 & 205.3 \\
GROBID (TEI only) & --- & 69.3--73.4 & --- & --- & --- & --- & --- & 2.5 \\
Qwen4-35B-A3B (Fixed) & 8.3\% & 0.0 & 0.0 & 0.0 & 0.0 & 2/16 & 0/0/0$^{*}$ & 60.4 \\
\rowcolor{msbg}
Qwen4-35B-A3B (PaperGlass) & \textbf{100\%} & \textbf{98.2} & \textbf{100.0} & 96.8 & 99.9 & 12/16 & \textbf{0/0/0} & 143.3 \\
Qwen3.8 Flash Next (Fixed) & 25.0\% & 0.0 & 0.0 & 0.0 & 0.0 & 2/16 & 0/0/0$^{*}$ & 91.0 \\
\rowcolor{msbg}
Qwen3.8 Flash Next (PaperGlass) & \textbf{100\%} & 97.9 & \textbf{100.0} & \textbf{97.8} & 99.9 & \textbf{15}/16 & \textbf{0/0/0} & 181.6 \\
\bottomrule
\end{tabularx}
\endgroup
\vspace{2pt}
\par\raggedright\scriptsize
$^{*}$Fixed baselines delivered only 1/12 (Qwen4-35B-A3B) and 3/12 (Qwen3.8 Flash Next) non-article inputs, with 0/8 complete articles.
\end{table}

\subsection{End-to-End Document Reconstruction}
\label{sec:res-documents}

\paragraph{Recoverable edits over single-pass failure.}
Under Fixed, a single invalid page can block delivery. Across both backends, Fixed delivered 4 of 24 requested outputs (16.7\%), all on single-page inputs. With \PaperGlassName{}, each backend delivered all 12 inputs, including all eight complete articles (Table~\ref{tab:documents}). Tracking local repair chains after rejected edits (Eq.~\ref{eq:transition}), 26 of 33 chains ended in a patch accepted by the host.

\paragraph{Document-level structure, citations, and responsive HTML.}
Across all six reference-bearing articles (196 edges), both \PaperGlassName{} backends emit zero false-positive bibliographic links (100\% precision, 189 and 188 true positives), outperforming GROBID TEI relations across every citation style (Qwen4-35B-A3B vs.\ Qwen3.8 Flash Next: 98.23\% vs.\ 99.65\% CS author--year, 91.67\% vs.\ 81.82\% CS numeric, and 100.0\% vs.\ 96.00\% eLife), while MinerU and Docling emit no bibliographic links. Offline Chromium click tests across 320, 480, and 1100\,px confirm that every emitted link navigates to its target entry (567/567 activations on Qwen4-35B-A3B; 564/564 on Qwen3.8 Flash Next), while the 7--8 misses preserve printed text intact on ambiguous mentions.

Both \PaperGlassName{} workflows recover every cross-page paragraph join without false merges (edging past MinerU and clearly outperforming Docling), match MinerU on READoc headings while far surpassing Docling, and exceed MinerU on CS table TEDS by 10.78 and 11.74 percentage points (with structure-only TEDS-S reaching 96.98\% and 98.02\% versus 91.43\% for MinerU and 85.88\% for Docling). Across all 24 \PaperGlassName{} HTML deliveries and 72 viewport checks (including the unseen 320\,px width), neither backend produces a single root horizontal overflow, whereas Docling frequently overflows narrow viewports and MinerU outputs Markdown rather than self-contained HTML.

\paragraph{Failure boundaries and metric sensitivity.}
Two boundaries remain clear. On the 16 olmOCR-Bench math items, Qwen3.8 Flash Next with \PaperGlassName{} matches MinerU (15/16), whereas Qwen4-35B-A3B trails solely by dropping boldface on four inline occurrences of the same repeated vector symbol rather than losing expression structure. On paragraph reading order, aggregate normalized edit distance across all articles is 0.107 for Qwen4-35B-A3B and 0.108 for Qwen3.8 Flash Next under \PaperGlassName{} (versus 0.060 for MinerU and 0.097 for Docling). Per-source inspection shows that \PaperGlassName{} achieves the lowest order distance on CS papers, while the aggregate is raised by READoc, whose Markdown reference encodes display equations as plain \TeX{} lines that form text anchors omitted by HTML MathML text extraction. We retain the unadjusted score and flag this representation sensitivity.

\subsection{Cross-Model Convergence and Interaction Cost}
\label{sec:res-cost}

\paragraph{Micro-level policy divergence, macro-level convergence.}
The two backends differed sharply in how often they inspected formulas under \LaTeX{} (Figure~\ref{fig:formula}b), yet their citation F1 scores on complete articles differed by only 0.27 percentage points (Table~\ref{tab:documents}). This agreement extends to individual citations. Of 196 citation edges, both backends recovered 184 and missed three. Qwen4-35B-A3B alone recovered five, and Qwen3.8 Flash Next alone recovered four. With the same handles and validation rules, both backends recovered all 19 required paragraph joins without a false merge, and their table TEDS scores differed by less than one percentage point.

\begin{table}[!ht]
\centering\footnotesize
\caption{Conversion costs for the runs reported in Table~\ref{tab:documents} (12 inputs, 62 pages). Both backends run locally at concurrency~1. Output includes reported reasoning tokens. Time sums task duration in minutes excluding offline scoring; specialist baselines take 2.5\,min (GROBID, 6 articles), 4.4\,min (MinerU), and 205.3\,min (Docling).}
\label{tab:cost}
\begingroup
\setlength{\tabcolsep}{6pt}
\setlength{\aboverulesep}{0pt}
\setlength{\belowrulesep}{0pt}
\renewcommand{\arraystretch}{1.15}
\begin{tabularx}{\linewidth}{@{}Xrrrrr@{}}
\toprule
Method & Calls & Input & Cache Hit $\uparrow$ & Output & Time (min) $\downarrow$ \\
\midrule
Qwen4-35B-A3B (Fixed) & 62 & 0.57M & 59.4\% & 0.66M & 60.4 \\
\rowcolor{msbg}
Qwen4-35B-A3B (PaperGlass) & 503 & 24.52M & 94.1\% & 1.33M & \textbf{143.3} \\
Qwen3.8 Flash Next (Fixed) & 62 & 0.59M & 63.9\% & 0.60M & 91.0 \\
\rowcolor{msbg}
Qwen3.8 Flash Next (PaperGlass) & 480 & 24.32M & \textbf{95.2\%} & 0.98M & 181.6 \\
\bottomrule
\end{tabularx}
\endgroup
\end{table}

\paragraph{Prefix caching and runtime trade-offs.}
Table~\ref{tab:cost} reports costs for the same runs as Table~\ref{tab:documents}. Both backends used more input and output tokens with \PaperGlassName{} than with Fixed, despite the savings in the isolated formula study. Cached tokens accounted for 94.1\% of input on Qwen4-35B-A3B and 95.2\% on Qwen3.8 Flash Next. Qwen3.8 Flash Next used fewer calls and output tokens than Qwen4-35B-A3B, yet took longer on the 62-page panel (181.6 vs.\ 143.3 minutes). On this setup, MinerU took 4.4 minutes and formula-enabled Docling took 205.3 minutes. Because both models run locally at concurrency~1 under constrained local compute, end-to-end wall time is bounded by local inference throughput; running the same workflow through online API providers would substantially reduce wall-clock time.

\section{Discussion and Conclusion}
\label{sec:discussion}

\paragraph{Action granularity and under-inspection.}
Effective handle granularity follows what the host can verify: binding one inspected table grid settles hundreds of cell transcriptions, whereas an ambiguous equation script needs local glyph inspection. The two backends inspected formulas at different rates even with identical access to the source. When the host cannot verify a detail such as the boldface of a vector symbol, the interface could explicitly request a visual check before accepting the edit.

\paragraph{Verification limits and scope.}
Host checks confirm compilation provenance and viewport geometry rather than mathematical equivalence; faulty PDF character mappings can still propagate through an exact binding, which is why content accuracy and delivery validity must be scored separately. While we evaluate short born-digital papers targeting HTML, edits operate on the format-neutral state $D$ and transfer to Markdown, JATS XML, or \LaTeX{} by swapping renderer $R$ and its verifier. Remaining limitations include a small transfer split, a single numeric-citation CS paper, two backends from one model family, and no estimates of run-to-run variance.

\paragraph{Conclusion.}
Separating semantic adjudication from deterministic serialization provides a clean, model-agnostic output interface for agentic document reconstruction. In the paired formula study, host compilation reduced mean output tokens by over 60\% on both backends, although notation accuracy declined on Qwen3.8 Flash Next. At the document level, both backends delivered all eight complete articles and achieved citation F1 above 97\% with the same handles and validation rules.

\clearpage
\begingroup
\small
\setlength{\bibsep}{4pt plus 1pt minus 1pt}
\bibliography{references}
\bibliographystyle{colm2026_conference}
\endgroup

\end{document}